\documentclass[a4paper,11pt,twocolumn,twoside]{article}

\usepackage{graphicx}
\graphicspath{{figures/}}
\usepackage{booktabs}
\usepackage{tabularx}

\usepackage{sepln_en}
\usepackage{fullname}

\usepackage[T5,LGR,T2A,T1]{fontenc}
\usepackage[utf8]{inputenc}

\usepackage[russian,spanish,es-nosectiondot, es-tabla, es-noindentfirst, es-nolists,english]{babel}
\usepackage{textalpha}
\usepackage{url}
\input epsf

\title{\textit{Imperio Argentina no es un nombre de \textsc{PER}}. An analysis of spans in Spanish NER datasets\thanks{The title of this paper alludes to the novel \textit{Malena es un nombre de tango} by Almudena Grandes.}}

\author {\textbf{Elena Álvarez-Mellado}\\
Departamento de Lingüística General\\
Universidad Autónoma de Madrid\\
elena.alvarezm@uam.es\\
}

\seplntranstitle{Imperio Argentina no es un nombre de \textsc{PER}. Análisis de los \textit{spans} en datasets de reconocimiento de entidades nombradas en español}

\seplnclave{reconocimiento de entidades nombradas, evaluación, documentación de datasets, español}

\seplnresumen{Los sistemas de reconocimiento de entidades nombradas (NER) se comparan
habitualmente mediante un valor F1 sobre unos datos de evaluación. Ese número nos dice poco sobre lo que los datos de evaluación evalúan de un sistema: cuántos
\textit{spans} de evaluación aparecían ya en el entrenamiento, si tienen etiquetas
consistentes y si los \textit{spans} nuevos se parecen a los de entrenamiento o no. En este
artículo analizamos los \textit{spans} de cinco datasets de NER en español (CoNLL-2002, CAPITEL, MultiCoNER I, WikiANN y PharmaCoNER) según estas dimensiones, usando una librería que publicamos y que funciona con cualquier dataset anotado en formato BIO. En los dos
datasets periodísticos (CAPITEL  y CoNLL-2002), el 60\% de los \textit{spans} de evaluación
aparecen en el entrenamiento, casi siempre con la misma etiqueta; la mayoría están formados por
una sola palabra y llevan  mayúscula inicial; y ambos datasets tienen un perfil casi
idéntico. Los resultados muestran que el español
carece de un benchmark de NER que cubra de forma sistemática casos difíciles que permitan evaluar la capacidad de generalización de los modelos.}

\seplnkey{named entity recognition, evaluation, dataset documentation, Spanish}

\seplnabstract{Named entity recognition (NER) systems are usually compared by a single F1
score on a fixed test set. That score says little about what the test set asks of a
system: how many test spans were already seen in training, whether they carry consistent
labels, and whether new spans resemble training spans. We profile the spans of five
Spanish NER datasets (CoNLL-2002, CAPITEL, MultiCoNER I, WikiANN and PharmaCoNER) along
these dimensions, using a package that we release and that works on any BIO-encoded
dataset. In the two newswire datasets (CAPITEL and CoNLL-2002), about two thirds of the test spans occur in
training, almost always with their own label; most spans are single, title-cased tokens;
and the two datasets have almost the same profile. These results highlight that Spanish
lacks a benchmark for NER that explores adversarial cases and that covers harder examples systematically so that the generalization capacity of models can be truly assessed.}

\firstpageno{1}

\begin{document}

% la siguiente instrucción sólo se debe usar si el abstract sobrescribe el texto
% la longitud variará según se necesite

\setlength\titlebox{20cm} % se aumenta el tamaño del espacio reservado para datos de título

\label{firstpage} \maketitle

%\begin{abstract}
%Resumen del artículo con una sangría a izquierda y derecha de 0.32
%cm, justificado por ambos lados, con tamaño de fuente 11.
%
%\end{abstract}

\section{Introduction}
\label{sec:intro}
Named entity recognition (NER) is the task of automatically identifying relevant spans of text (such as proper names) from a sentence.
Traditionally, NER has been framed as a sequence labeling problem, in which each token in the sentence receives a tag and the span delimitation is performed through encoding prefixes, such as BIO \cite{ramshaw-marcus-1995-text}, BILOU \cite{ratinov-roth-2009-design}, etc.

NER belongs to the family of span identification tasks, together with chunking or
multiword expression processing \cite{papay-etal-2020-dissecting}. NER models are usually
compared by their F1 score on the test set of a benchmark dataset. As useful as it may be,
a single score says little about what models are capable and not capable of
\cite{fu-etal-2020-interpretable}. A test span that occurred in training with the same
label can be labeled by memorisation. A new span, or a span that occurred in training with
another label, requires the model to generalise. Two models with the same F1 score may get
there in very different ways, and two test sets of the same size may ask very different
things of a model.

What a test set asks of a model depends on the spans it contains and on their relation to
the training set. How many of the test spans are new, and how many are simply repetitions
of spans seen during training? Does the dataset contain ambiguous spans, that is, spans
that were seen in training with more than one label? Do the new spans look like the spans
seen in training, or are they different? Are certain shapes and contexts (long spans,
lowercase spans, spans at the beginning of a sentence) represented at all? Unless this
information is made explicit, an F1 score cannot tell us what a model has learned. This
information, however, is rarely reported when a dataset is released or used.

In this work we analyze the spans of five datasets on which Spanish NER is commonly
evaluated: CAPITEL, CoNLL-2002, MultiCoNER I, WikiANN and PharmaCoNER. We build on the
dimensions that \namecite{alvarez-mellado-gonzalo-2024-characterizing} proposed for
anglicism detection, adapt them to NER, and add measures of span shape based on character
language models. We implement them in a package that profiles any BIO-encoded dataset.
The profiles show that the two newswire benchmarks (CoNLL-2002 and CAPITEL) largely reuse training spans, that
most of their spans are short and title-cased, and that the two datasets are nearly
interchangeable.

The paper is organised as follows. Section~\ref{sec:related} reviews previous work.
Section~\ref{sec:rationale} explains why the properties of spans matter for NER.
Section~\ref{sec:experiments} presents the dimensions, the package and the datasets. Section~\ref{sec:results} reports the profiles,
and Section~\ref{sec:discussion} discusses what they mean for the evaluation of Spanish
NER. 

\section{Related work}
\label{sec:related}

%\subsection{Fine-grained evaluation of span identification}

Previous research has questioned the practice of evaluating systems on a single standard
test set. \namecite{gorman-bedrick-2019-need} showed that system rankings that hold on a
standard split may not hold on random splits, and \namecite{sogaard-etal-2021-need} argued
that random splits also lead to overly optimistic estimates, and that multiple independent
test sets or biased splits give more realistic ones.

In NER, a line of work has looked at which test instances are hard.
\namecite{augenstein-etal-2017-generalisation} quantified how NER performance depends on
whether test entities were seen in training, and found that systems rely heavily on surface
forms seen in training and have problems generalising beyond them.
\namecite{bernier-colborne_hardeval_2020} proposed evaluating on subsets of challenging
test tokens (unknown words and tokens whose label differs from training) and found that
these tokens account for most errors, although they are a small fraction of the test set.
\namecite{tu-lignos-2021-tmr} proposed recall metrics on tough mentions: unseen mentions
and type-confusable mentions, that is, token sequences with several entity types.  \namecite{lin-etal-2020-rigorous} observed that
standard NER benchmarks have strong name regularity, high mention coverage and sufficient
context diversity, and removed each of these properties from the benchmarks to measure
their impact on generalisation.

Other work characterises tasks and datasets through span attributes.
\namecite{papay-etal-2020-dissecting} described span identification tasks by properties
such as span frequency, span length and the distinctiveness of spans and of their
boundaries, and used them to predict model performance: frequent spans are easier to
learn, and longer spans are harder to retrieve. \namecite{fu-etal-2020-interpretable}
partitioned test sets into buckets by entity attributes (entity length, sentence length,
entity frequency, label consistency, among others) and compared models across buckets and
datasets.

The closest antecedent of this work is \namecite{alvarez-mellado-gonzalo-2024-characterizing},
who proposed a set of formal dimensions to characterise spans in sequence labeling
evaluation, grouped into intrinsic dimensions (span length, graphotactic compliance),
contextual dimensions (sentence-initial position, quotation marks, capitalisation,
adjacent spans) and novelty dimensions (seen spans, type-confusable spans, unseen
tagging). Applied to anglicism detection in Spanish, the dimensions showed that the best
system overall was outperformed by other models on certain types of spans, and that some
phenomena were under-represented in the test set. The present work takes this proposal to
NER. It applies the dimensions to datasets rather than to system outputs, and replaces the
binary notion of graphotactic compliance with continuous measures of span shape.
%, a possibility that \namecite{alvarez-mellado-gonzalo-2024-characterizing} already pointed to.

%\subsection{Adversarial evaluation and dataset documentation}

%Adversarial test sets are one way to probe what standard test sets leave out. RockNER
%\cite{lin-etal-2021-rockner} replaces entities with other entities of the same class from
%Wikidata and perturbs their contexts; models trained on OntoNotes lose performance and
%seem to memorise in-domain entity patterns instead of reasoning from the context.
%\namecite{vajjala-balasubramaniam-2022-really} built adversarial test sets for an English
%NER dataset by replacing selected entities while keeping their contexts, and evaluated
%models across genres and random splits.

\section{Rationale}
\label{sec:rationale}

Not all spans in a NER test set are equally hard to retrieve. The first thing that makes a
difference is whether the span was seen during training. As
\namecite{bernier-colborne_hardeval_2020} point out, labeling a token that was seen in
training, always with the same label, is trivial: it suffices to assign the label it had
in training. A test set where all the spans also appeared in the training set will
therefore be much easier than one where all the test spans are new, and the share of new
spans tells us how much of a test set actually measures generalisation.

Having seen a span in training, however, is no guarantee. Polysemous spans are prevalent
in language: \textit{Planetas} can be a common noun that means ``planets'', but it is also
the name of a Spanish indie music band; \textit{Podemos} is a conjugated form of the verb
\textit{poder}, but also the name of a Spanish left-wing political party; \textit{San
Sebastián} can refer both to a city in the Basque Country and to a catholic saint. The fact that a given span was seen during training with a certain label does not entail that it will be
labeled correctly at test time, where it may carry another label. Seen
spans that occur in training with more than one label are therefore harder than seen
spans with a single label.

New spans are not equally hard either. Some new spans look like the spans of their label
seen in training, that is, they are more \emph{prototypical}. A model that only saw
canonical Spanish person names, such as \textit{Pedro López}, \textit{Mar García} or
\textit{Marta Sanz}, will probably recognise \textit{Pedro García} as a person even if it
never saw it, but it may be perplexed by less canonical person names, such as nicknames
(\textit{El Bigotes}) or the names of flamenco singers (\textit{Tomatito}, \textit{La Niña
de los Peines}). 

To make things worse, a span may look less like a span of its own label
than like a span of another label. \textit{Imperio Argentina}, the stage name of the Argentinian
singer and actress, looks more like an organisation or a location than like a person name,
and in fact systems labeled it as ORG and OTHER when it appeared in the CAPITEL shared task
at IberLEF 2020 \cite{alvarez2020two}.

Finally, NER is sensitive to context, and the same span can be easier or harder to retrieve
depending on how it appears in the sentence. In Spanish, capitalisation is a strong cue for
proper names, so a span at the beginning of a sentence, where every word is capitalised
anyway, or a span written in lowercase loses that cue. Quotation marks may help a model to
find a span (such as works of art), and two adjacent spans may be merged or split wrongly.

What lies at the crux of the issue is that the \emph{retrievability} of a span (how easy or
difficult it is to retrieve) depends on whether the span was seen in training, on the
labels it was seen with, on its shape and on the context it appears in. How hard a test set
is depends on how its spans are distributed along these properties. However, none of these
properties are reported when NER datasets are documented, and without them an F1 score
cannot tell us what a model is and is not capable of.

\section{Experiments}
\label{sec:experiments}
Following the ideas presented in Section \ref{sec:rationale} and in order to answer the questions posed in Section \ref{sec:intro}, we analyze the spans contained in five standard datasets for Spanish NER using the \texttt{anonymized} Python package. 

\subsection{Span dimensions}
\label{sec:package}

Following the reasoning in Section~\ref{sec:rationale}, and building on
\namecite{alvarez-mellado-gonzalo-2024-characterizing}, we characterise every test span
along three groups of dimensions: novelty, intrinsic and contextual. All of them are
computed from the training and test files alone; no NER system is involved.

\subsubsection{Novelty dimensions}

Novelty dimensions describe a test span in relation to the training set. 
\paragraph{Seen/new.} A test span is
\emph{seen} if its exact word sequence (case-sensitive) occurs in the training split,
either as a whole span or as a sequence of non-span (O) tokens; occurrences inside a longer
span do not count. Otherwise the span is \emph{new}. 
\paragraph{Ambiguous/Unambiguous/Unseen label.} Seen spans are then divided by the
labels they carry in training, with O counted as a label: spans seen only with their own
label (\emph{unambiguous}); spans seen with their own label and with others (\emph{ambiguous}); and spans never
seen with their own label (\emph{unseen label}). 

For instance, in the CoNLL-2002 test set, \textit{EFECOM} was
seen 85 times in training, always as ORG; \textit{España} was seen as LOC (147 times) and
as ORG (29 times); \textit{Herrera}, a person in the test set, was seen in training only
as a location; and \textit{Emma Ozores} was never seen.
%The last two groups correspond to the type-confusable and unseen-tagging dimensions of \namecite{alvarez-mellado-gonzalo-2024-characterizing}. 
We report the share of new spans
over all test spans, and over seen spans the share of \emph{multi-label} spans (seen with
more than one label) and of spans never seen with their own label (see Figure \ref{fig:identity}).

\subsubsection{Intrinsic dimensions}

Intrinsic dimensions describe the span itself (regardless of its context) in terms of length (number of words that make the span) and shape (\textit{Ministerio de Justicia} looks like a typical
Spanish organisation, \textit{psDEg} does not), through a
character-level LSTM language models trained on the training split, which score how a
string looks in bits per character\footnote{Labels with fewer than 20 training spans get no model. The models
were run with 32-dimensional character embeddings, 128 hidden units, 10 epochs, one seed),
and their scores are relative to one training set: they compare spans within a dataset,
not across datasets.}.

\paragraph{Prototypicality.} One
model per label, trained on the training spans of that label, gives the span's
\emph{prototypicality}: how much it looks like the training spans of its label (lower is
more typical). 

\paragraph{Label fit.} The difference between a span's score under its own label's model and its
best score under the other labels' models is its \emph{label fit}: a negative value means
that the span looks more like another label than like its own, as \textit{Imperio
Argentina} does for PER. 

\paragraph{Surprisal.} A model trained on the O tokens gives the
\emph{surprisal} of a span (mean over its tokens): how much words in the span look like ordinary words (O words). Surprisal captures how unusual words inside a span are compared to ordinary words outside of a span. Spans consisting of foreign proper nouns will have a higher surprisal than native nouns.  

\subsubsection{Contextual dimensions}

Contextual dimensions describe how the span appears in the sentence. 
\paragraph{Casing.} Span casing based on the first cased letter: title case, all caps, lowercase, or mixed (as in
\textit{iPhone}). In Spanish, capitalisation is a strong cue for proper names, so spans
that are not title-cased may be harder to find. 
\paragraph{Sentence-initial.} Spans in sentence-initial position lose part of
the capitalziation cue, since every sentence starts with a capital letter. \paragraph{Quotation marks.} Spans that are
directly enclosed in quotation marks may be easier for models to find (for instance, when retrieving spans of works of arts).

\paragraph{Adjacency.} Spans immediately preceded by another span (as in \textit{Cambridge Massachusetts}) may lead to segmentation
errors.

\subsection{The \texttt{cascabel} package}
\label{sec:package}

We implement these dimensions in \texttt{cascabel}\footnote{\url{https://github.com/lirondos/cascabel}}, a Python package that reads a
training and a test file in CoNLL format (BIO, IOB1 or BIOES encoding) and produces a
profile of the test set: the share of test spans per dimension, overall and per label, and
a table with every test span and its values.

\subsection{Datasets}
\label{sec:datasets}

We use the package to profile five datasets on which Spanish NER is commonly evaluated: two newswire
benchmarks (CoNLL-2002, CAPITEL), two multilingual datasets that include Spanish (MultiCoNER I, WikiAnn), and a biomedical dataset (PharmaCoNER)
(Table~\ref{tab:datasets}).

\paragraph{CoNLL-2002} \cite{tjong-kim-sang-2002-introduction} contains newswire from the EFE news
agency annotated with PER, LOC, ORG and MISC, and has been the standard Spanish NER
benchmark for two decades. 
\paragraph{CAPITEL} \cite{porta-zamorano-espinosa-anke-2020-capitel}, the
NER dataset of the CAPITEL shared task at IberLEF 2020, contains Spanish news annotated with
PER, LOC, ORG and OTH. It is the largest of the two newswire datasets (31,312 training and
10,226 test spans, against 18,798 and 3,559 in CoNLL-2002). 

\paragraph{MultiCoNER I}
\cite{malmasi-etal-2022-multiconer} contains lowercased sentences from Wikipedia,
questions and search queries, annotated with six labels (PER, LOC, GRP, CORP, PROD and CW,
creative work); its test set (265,748 spans) is about twelve times larger than its training
set. 

\paragraph{WikiANN} \cite{pan-etal-2017-cross} is annotated automatically from Wikipedia with
PER, LOC and ORG. 

\paragraph{PharmaCoNER} \cite{gonzalez-agirre-etal-2019-pharmaconer} annotates
clinical case reports with chemical and protein mentions (NORMALIZABLES,
NO\_NORMALIZABLES, PROTEINAS and UNCLEAR); it is the smallest dataset and its labels are
very unbalanced.

Each dataset is profiled on its training and test splits (\textit{testb} for CoNLL-2002);
development sets are not used.

\begin{table*}[t]
\begin{center}
\small
\begin{tabularx}{\textwidth}{@{}lXcrrrr@{}}
\toprule
Dataset & Domain & Labels & \multicolumn{2}{c}{Training} & \multicolumn{2}{c}{Test}\\
\cmidrule(lr){4-5}\cmidrule(l){6-7}
 & & & sent. & spans & sent. & spans\\
\midrule
CAPITEL & news & 4 & 22,647 & 31,312 & 7,550 & 10,226\\
CoNLL-2002 & news (EFE) & 4 & 8,323 & 18,798 & 1,517 & 3,559\\
MultiCoNER I & Wikipedia, questions, queries & 6 & 15,300 & 22,528 & 217,887 & 265,748\\
WikiANN & Wikipedia & 3 & 20,000 & 24,750 & 10,000 & 12,260\\
PharmaCoNER & clinical case reports & 4 & 8,129 & 3,786 & 3,952 & 1,840\\
\bottomrule
\end{tabularx}

\end{center}
\caption{\label{tab:datasets}Spanish NER datasets: domain, number of labels, and sentences and spans in the training and test splits.}
\end{table*}

\section{Results}
\label{sec:results}

Table~\ref{tab:identity} summarises novelty and length, and Figure~\ref{fig:dimensions}
the share of test spans per dimension in each dataset; further figures are in
Appendix~\ref{app:figures}. We organise the results around the questions raised in the
introduction.

\begin{table*}[t]
\begin{center}
\small
\begin{tabular*}{\textwidth}{@{\extracolsep{\fill}}lrrrrr@{}}
\toprule
Dataset & New & Multi-label & Unseen label & Length 1 & Mean length\\
 & (\% all) & (\% seen) & (\% seen) & (\%) & (tokens)\\
\midrule
CAPITEL & 31.8 & 36.8 & 3.7 & 59.7 & 1.69\\
CoNLL-2002 & 37.7 & 42.7 & 3.1 & 62.7 & 1.74\\
MultiCoNER I & 71.2 & 33.5 & 9.6 & 34.2 & 2.22\\
WikiANN & 62.3 & 11.4 & 0.5 & 20.1 & 3.04\\
PharmaCoNER & 31.4 & 13.8 & 0.7 & 82.3 & 1.26\\
\bottomrule
\end{tabular*}

\end{center}
\caption{\label{tab:identity}Test spans with respect to training: new spans (\% of all test spans), seen spans carrying several labels in training and seen spans never seen with their own label (\% of seen test spans), one-token spans (\%) and mean span length.}
\end{table*}

\begin{figure*}[t]
  \centering
  \includegraphics[width=\textwidth]{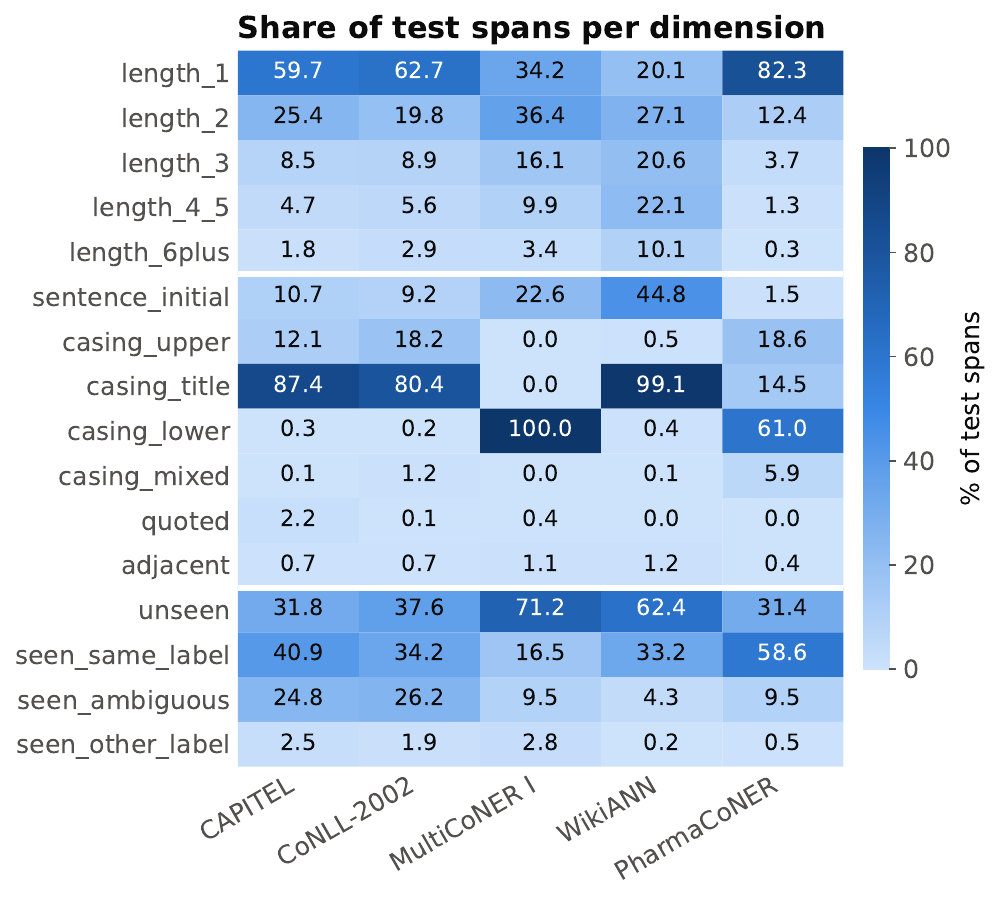}
  \caption{Share of test spans per dimension.}
  \label{fig:dimensions}
\end{figure*}

\subsection{How many test spans are new?}

\begin{figure*}[t]
  \centering
  \includegraphics[width=\textwidth]{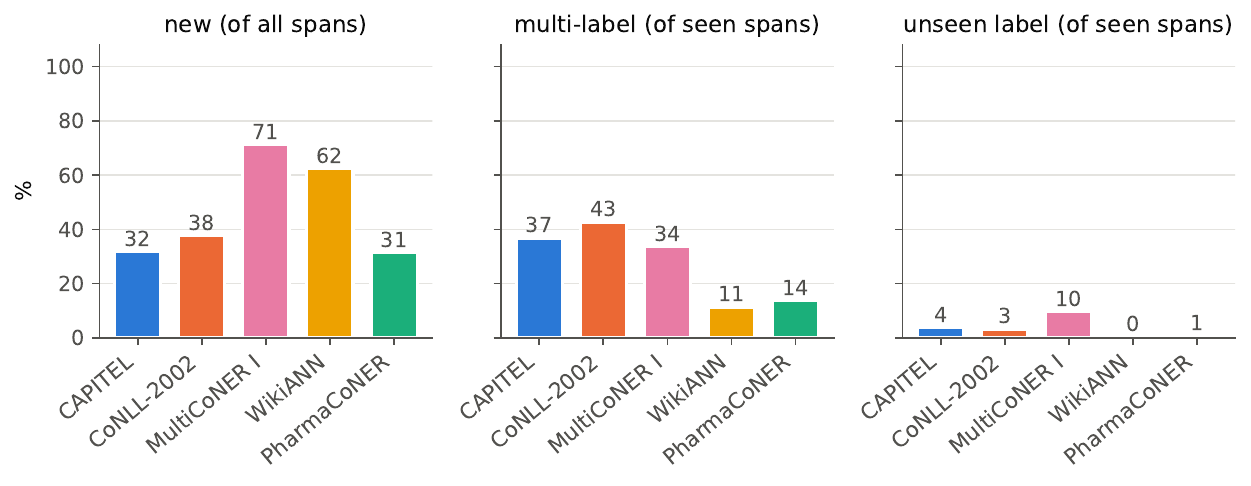}
  \caption{Share of test spans that are new (never seen in training), multi-label (seen in training with more than one label) and unseen label (never seen in training with that label).}
  \label{fig:identity}
\end{figure*}

In CAPITEL, CoNLL-2002 and PharmaCoNER, about two thirds of the test spans occur in the
training split as whole spans: only 31.8\%, 37.7\% and 31.4\% of test spans are new
(Table~\ref{tab:identity}, Figure~\ref{fig:identity}). When a test span has been seen,
its gold label is almost always among the labels it carried in training: only 3.7\%
(CAPITEL), 3.1\% (CoNLL-2002) and 0.7\% (PharmaCoNER) of seen spans never occur in
training with their own label. MultiCoNER (71.2\% new) and WikiANN (62.3\% new) behave
differently: most of their test spans are new.

New does not mean unfamiliar. Among new spans, 68.7\% in CAPITEL and 61.7\% in CoNLL-2002
contain at least one word that occurs inside a training span (of any label); the share is
86.9\% in WikiANN and 65.0\% in MultiCoNER. A new span such as \textit{Ministerio de
Medio Ambiente} (CAPITEL) shares most of its words with spans seen in training. PharmaCoNER, where 82\%
of the spans are a single token, is the exception (27.2\%).

Test sets also repeat the same spans within themselves. The most frequent test span in
both newswire datasets is \textit{EFE}, the news agency, with 193 occurrences in CAPITEL
and 172 in CoNLL-2002, where it alone accounts for 4.8\% of the test spans. The ten most
frequent span texts (\textit{EFE}, \textit{España}, \textit{Madrid}, \textit{Gobierno},
etc.) account for 8.5\% of the test spans in CAPITEL and 12.7\% in CoNLL-2002. Since F1 is
computed over span occurrences, each of these frequent, seen spans weighs on the score as
many times as it occurs.

The share of new spans also differs widely across labels (Figure~\ref{fig:newbylabel}).
Person names are the most often new label in every general-domain dataset (45\% in
CAPITEL, 67\% in CoNLL-2002, 88\% in MultiCoNER, 75\% in WikiANN), whereas locations are
the least often new (19\%, 22\%, 63\% and 43\%). The catch-all labels are in between (OTH:
44\%; MISC: 59\%). An overall score therefore blends recognising names that were already
seen, mostly locations, with generalising to new ones, mostly persons.

\subsection{Are seen spans ambiguous?}

Among seen test spans, 36.8\% (CAPITEL) and 42.7\% (CoNLL-2002) occur in training with
more than one label, counting O as a label. Ambiguity is very uneven across labels: it
affects 61.4\% (CAPITEL) and 58.2\% (CoNLL-2002) of seen locations, but only 6.6\% and
5.8\% of seen person names. Much of it comes from the metonymic use of place names:
in the CAPITEL training set, \textit{España} occurs 503 times as LOC and 107 times as ORG,
and \textit{Madrid} 372 times as LOC and 22 times as ORG. Label pairs are concentrated
accordingly (Figure~\ref{fig:labelpairs}): LOC--ORG is the most frequent pair in both
newswire datasets (368 distinct span texts in CAPITEL, 214 in CoNLL-2002), followed by
ORG--OTH (307) in CAPITEL and MISC--ORG (70) in CoNLL-2002. The catch-all labels also clash
with O: in CAPITEL, 138 span texts occur both as OTH and as non-spans.

Ambiguity does not mean that the gold label is hard to guess from training. For 80.3\%
(CAPITEL) and 86.5\% (CoNLL-2002) of the ambiguous test spans, the gold label is the most
frequent label of that span in training. MultiCoNER is the dataset where training is least
informative: 9.6\% of its seen spans never occur in training with their own label, and the
gold label of ambiguous spans is the most frequent one in only 67.4\% of cases. WikiANN has
the least ambiguity (11.4\% of seen spans are multi-label), plausibly because its labels
are derived automatically and consistently from Wikipedia.

\subsection{What do test spans look like?}

\begin{figure*}[t]
  \centering
  \includegraphics[width=\textwidth]{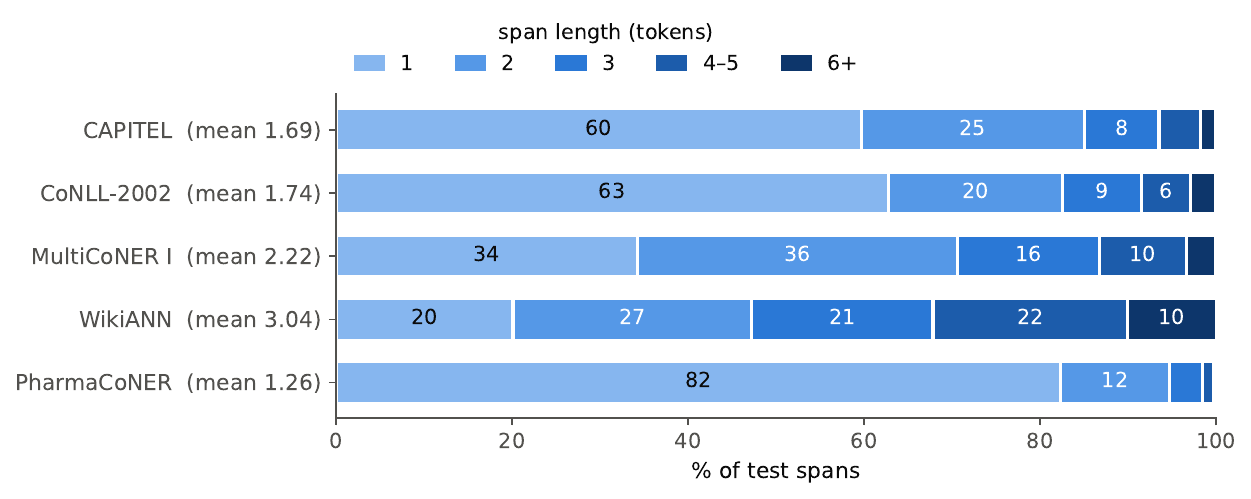}
  \caption{Span length of test spans (tokens).}
  \label{fig:length}
\end{figure*}

Between 60\% and 63\% of the test spans in the two newswire datasets are a single word items,
and 82\% in PharmaCoNER (Figure~\ref{fig:length}); long spans (six words or more) make up
1.8\% (CAPITEL) and 2.9\% (CoNLL-2002). Most newswire spans are title-cased (87\% and
80\%) and the rest are mostly all caps (12.1\% and 18.2\%), largely acronyms
(Figure~\ref{fig:dimensions}). Lowercase spans are almost absent (0.3\% and 0.2\%). Only
10.7\% and 9.2\% of the spans start a sentence, so capitalisation is available as a cue
for nearly all spans. Quoted spans (2.2\% and 0.1\%) and adjacent spans (0.7\% in both)
are rare, so these test sets say little about how systems handle them.

The other datasets depart from this profile in ways tied to how they were built.
MultiCoNER is entirely lowercased, so casing carries no signal, and 22.6\% of its spans
are sentence-initial, as expected from short questions and queries. WikiANN spans are long
(3.04 words on average; 10.1\% have six words or more) and 44.8\% of them start the
sentence, plausibly a consequence of Wikipedia titles and automatic annotation.
PharmaCoNER spans are mostly lowercase (61\%) or all caps (18.6\%), and almost never start
a sentence (1.5\%).

\subsection{Do new spans look like training spans?}

In every dataset, new spans are less typical of their label than seen spans
(Figure~\ref{fig:prototypicality}). Part of this gap is built in, since seen spans are
scored by models trained on them. The examples are more telling (Table~\ref{tab:examples}):
the most typical new spans are formulaic (\textit{Ministerio de \ldots}, \textit{Miguel
Ángel Rodríguez}, \textit{Organización territorial de \ldots}), while the least typical are
acronyms, codes and names in other scripts. Many new spans thus follow templates already
familiar from training.

%Against ordinary words, new and seen spans look alike in newswire. Under the model of
%non-span tokens, the surprisal distributions of new and seen spans overlap by 88\% in both
%newswire datasets (Figure~\ref{fig:surprisal}): how unusual a span looks does not separate
%new from seen spans there. MultiCoNER is the exception, with 71\% overlap.

\begin{table*}[t]
\begin{center}
\scriptsize
\begin{tabularx}{\textwidth}{@{}llXX@{}}
\toprule
Dataset & Label & Most typical new spans & Least typical new spans\\
\midrule
CAPITEL & LOC & \textit{Estados Unidos de América}; \textit{Estación de Córdoba}; \textit{Palacio de los Deportes de la Comunidad de Madrid} & \textit{DC}; \textit{PCTY}; \textit{Cee}\\
CAPITEL & ORG & \textit{Ministerio de Medio Ambiente}; \textit{Ministerio de Justicia}; \textit{Administración de Justicia} & \textit{psDEg}; \textit{G-5}; \textit{Nvdia}\\
CAPITEL & OTH & \textit{Premio Nobel de Medicina 2016}; \textit{Salón Internacional de la Moda}; \textit{Día de la Mujer} & \textit{N-634}; \textit{AH1N1}; \textit{MD'M}\\
CAPITEL & PER & \textit{Miguel Ángel Rodríguez}; \textit{José Luis Fernández}; \textit{Daniel Rodríguez} & \textit{AC3}; \textit{Tâlût}; \textit{Vd.}\\
\midrule
CoNLL-2002 & LOC & \textit{Palacio de la Cultura}; \textit{Palacio de la Magdalena de Santander}; \textit{plaza del Ayuntamiento} & \textit{CZE}; \textit{CRO}; \textit{Nis}\\
CoNLL-2002 & MISC & \textit{Agricultura. Medio Ambiente}; \textit{Economía. Empleo}; \textit{Juegos Olímpicos de Sydney 2000} & \textit{NE9777}; \textit{IEH}; \textit{LV}\\
CoNLL-2002 & ORG & \textit{Universidad de Extremadura}; \textit{Consejería de Servicios Sociales}; \textit{Consellería de Educación} & \textit{Hdp}; \textit{CID/Gallup}; \textit{Rolo 1474}\\
CoNLL-2002 & PER & \textit{Francisco Vázquez}; \textit{Rafael Rodríguez}; \textit{Angel Fernández} & \textit{Tip}; \textit{Fernando\textquotedbl Lobo\textquotedbl Núñez}; \textit{Ashkenazi}\\
\midrule
MultiCoNER I & CORP & \textit{sony music entertainment}; \textit{sony entertainment}; \textit{american music records} & \foreignlanguage{russian}{\textit{лукойл}}; \foreignlanguage{russian}{\textit{сокол}}; \foreignlanguage{russian}{\textit{кбха}}\\
MultiCoNER I & CW & \textit{festival de eurovisión}; \textit{festival de la canción de eurovisión 2019}; \textit{festival de la canción de eurovisión 2000} & \foreignlanguage{russian}{\textit{тевкелев}}; \foreignlanguage{russian}{\textit{плещут холодные волны}}; \foreignlanguage{russian}{\textit{ынйыкай и юлдыкай}}\\
MultiCoNER I & GRP & \textit{universidad de madrid}; \textit{partido nacional}; \textit{organización internacional} & \textit{+44}; \textit{:b:n:}; \textit{nēnēs}\\
MultiCoNER I & LOC & \textit{provincia de valencia}; \textit{provincia del norte}; \textit{departamento de francia} & \foreignlanguage{russian}{\textit{няръянa мар}}; \textit{e004}; \textit{a 995}\\
MultiCoNER I & PER & \textit{alejandro fernández}; \textit{fernando fernández}; \textit{francisco antonio} & \foreignlanguage{russian}{\textit{грецкий}}; \textit{καλάθης}\\
MultiCoNER I & PROD & \textit{mantequillas}; \textit{playstation 1}; \textit{mamposteria} & \foreignlanguage{russian}{\textit{уха}}; \foreignlanguage{russian}{\textit{кпв}}; \textit{àmàlà}\\
\midrule
WikiANN & LOC & \textit{Organización territorial de Alemania}; \textit{Organización territorial de Venezuela}; \textit{Organización territorial de Portugal} & \textit{Mitilene ( Μυτιλήνη )}; \textit{Santoríni ( Σαντορίνη )}; \textit{Peć}\\
WikiANN & ORG & \textit{Selección de fútbol de Italia}; \textit{Ejército de los Estados Unidos}; \textit{Selección de fútbol de Japón} & \textit{ŁKS Łódź}; \textit{U2}; \textit{\fontencoding{T5}\selectfont Cà phê sữa đá}\\
WikiANN & PER & \textit{Manuel Rodríguez}; \textit{Nicolás Sánchez ( futbolista )}; \textit{José María López} & \textit{NTSC}; \textit{KEIKO}; \textit{OX}\\
\midrule
PharmaCoNER & NORMALIZABLES & \textit{cloruro cálcico}; \textit{Corticoides}; \textit{ácido acetil-salicílico} & \textit{BH4}; \textit{FK}; \textit{Ga-67}\\
PharmaCoNER & NO\_NORMALIZABLES & \textit{fluoropirimidinas}; \textit{Harvoni}; \textit{McGhan} & \textit{Ora-Sweet}; \textit{Ora-Plus}; \textit{GranuFoam Silver}\\
PharmaCoNER & PROTEINAS & \textit{inmunoglobulina}; \textit{Proteinas totales}; \textit{anticuerpo antifosfolípidos} & \textit{GGT=52U}; \textit{ANTI-SSB}; \textit{pS}\\
PharmaCoNER & UNCLEAR & \textit{CVP}; \textit{DHAP}; \textit{FEC} & \textit{PETHEMA-LAM 99}; \textit{LSI EWSR1}; \textit{R-CHOPx8}\\
\bottomrule
\end{tabularx}
\end{center}
\caption{\label{tab:examples}Most and least typical new test spans per label (three each). Spans in Hebrew, Arabic or CJK scripts and spans with emoji are left out.}
\end{table*}

\begin{figure*}[t]
  \centering
  \includegraphics[width=0.49\textwidth]{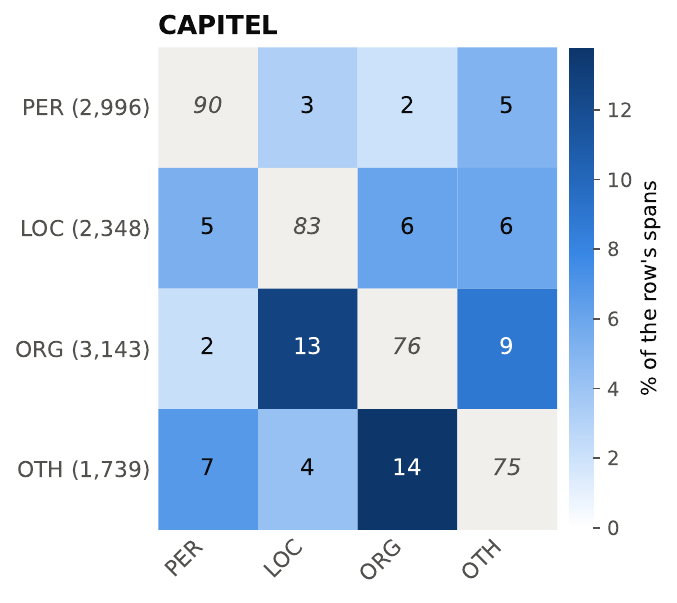}\hfill
  \includegraphics[width=0.49\textwidth]{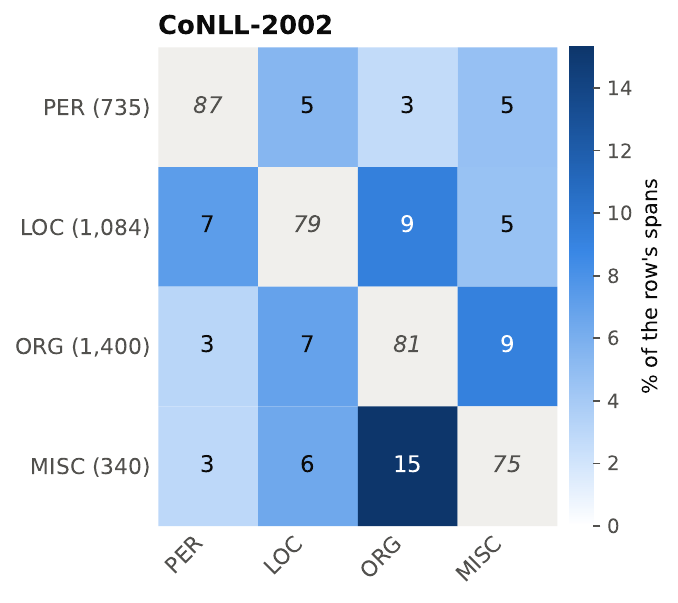}\\[2mm]
  \includegraphics[width=0.49\textwidth]{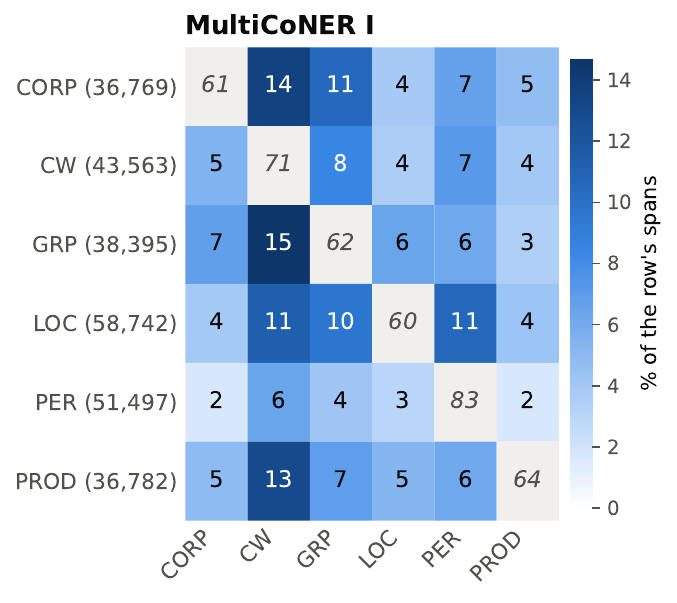}\hfill
  \includegraphics[width=0.49\textwidth]{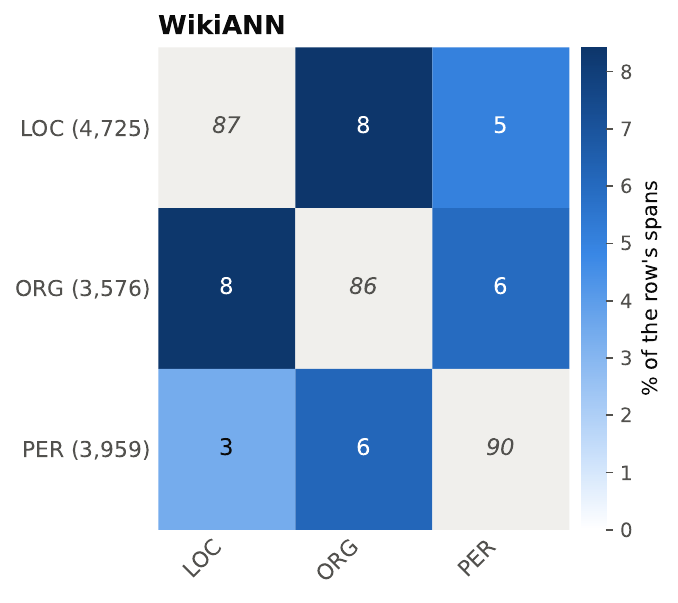}
  \caption{Gold label (rows, with number of test spans) vs the label whose character model fits each test span best (columns); each row sums to 100\%; the grey diagonal (spans that fit their own label best) is not coloured. PharmaCoNER is not shown.}
  \label{fig:lookslike}
\end{figure*}

Some new spans look like another label. In both newswire datasets, between 75\% and 90\%
of the test spans of each label fit their own label's model best
(Figure~\ref{fig:lookslike}). The rest lean mainly towards ORG: 14\% of OTH spans in
CAPITEL and 15\% of MISC spans in CoNLL-2002 fit the ORG model best, and 13\% of ORG spans
in CAPITEL fit the LOC model (7\% in CoNLL-2002). The new spans that look most like another
label fall into a few recurring types (Table~\ref{tab:lookslike}): surnames (PER) that look like place names (LOC)
(\textit{Chamorro}, \textit{Torrens}); country codes in sports
results (\textit{CRO}, \textit{CZE}), annotated as LOC but shaped like ORG acronyms. Some
of these spans are probably annotation errors (\textit{Universidad Pompeu Fabra} as PER,
\textit{Fundación Mapfre} as LOC), so the measure also points to noise in the gold
standard.

\subsection{Are CAPITEL and CoNLL-2002 different?}

CAPITEL and CoNLL-2002 show almost the same profile on every dimension:  new spans (31.8\% and 37.7\% repectively), multi-label seen spans (36.8\% and 42.7\% ), single-token spans (59.7\% and 62.7\% ), title-cased spans (87\% and 80\%), the same main label pairs, and the same leaks towards ORG in the shape models
(Table~\ref{tab:identity}, Figures~\ref{fig:dimensions} and~\ref{fig:lookslike}). Both
contain Spanish newswire, and both mention the same agency, places and institutions most
often. Evaluating on both therefore adds little diversity of phenomena: a system tested on
the two benchmarks is tested twice on largely the same kinds of spans.

\section{Discussion}
\label{sec:discussion}

\subsection{What F1 score hides}

In CAPITEL, 40.9\% of the test spans were seen in training with their own label only, and
another 24.8\% are ambiguous spans whose gold label is, in most cases, their most frequent
label in training; in CoNLL-2002 these shares are 34.2\% and 26.2\%. Such spans can in
principle be labeled from memory. The remaining spans are new, or were seen only with other
labels. An F1 score averages over all these spans, weighted by how often they occur, so that
a single span such as \textit{EFE} counts 172 times in CoNLL-2002. The mixture also changes
from one dataset to another: spans seen only with their own label make up 40.9\% of the
CAPITEL test set, 16.5\% of MultiCoNER and 58.6\% of PharmaCoNER. Comparing F1 scores
across datasets therefore compares different mixtures of tasks, and an improvement on one
benchmark may come from any part of the mixture.

Previous work has shown that unseen and type-confusable spans account for a large part of
the errors of NER systems \cite{augenstein-etal-2017-generalisation,bernier-colborne_hardeval_2020,tu-lignos-2021-tmr}.
The profiles show how these spans, and spans with other properties, are distributed in the
datasets that Spanish NER is evaluated on. They do not show how systems perform on each
group; for that, scores have to be reported per dimension. The profiles also tell us where
such a breakdown would be uninformative: with 0.1\% quoted spans in CoNLL-2002 and 0.3\%
lowercase spans in CAPITEL, there are too few cases to say anything about them.

\subsection{Documenting NER datasets}

Data statements \cite{bender-friedman-2018-data} describe where a dataset comes from and
whom it represents. For span identification, the spans themselves also need describing.
We propose that NER datasets be released with a span profile: the share of new spans,
overall and per label; the share of multi-label spans and of spans never seen with their
own label; the distributions of length, casing and position; and the most frequent test
spans. Such a profile tells users which phenomena a test set covers, and how well aligned
the training and test splits are. It can also help when building a dataset, to decide how
to distribute spans across splits or to detect under-represented phenomena, and the label-fit measure points to
candidate annotation errors (Table~\ref{tab:lookslike}). 

\subsection{Towards better benchmarks for Spanish NER}

The spans in Spanish newswire NER datasets share a narrow set of characteristics: they
are mostly single-word, title-cased, and seen in training with their own label, with
label inconsistency confined to a few label pairs. Scores on these benchmarks say little
about spans outside this set, and having two benchmarks with almost the same profile does
not widen it. To our knowledge, Spanish lacks a benchmark with adversarial cases, in which
the range of span types and contexts is explored systematically. Methods such as RockNER
\cite{lin-etal-2021-rockner} or the perturbed test sets of
\namecite{vajjala-balasubramaniam-2022-really} exist for English. The dimensions used here
suggest what such a benchmark should cover: new and seen spans in known proportions,
ambiguous spans whose gold label is not the most frequent one, lowercase and
sentence-initial spans, long and adjacent spans, spans that look like another label, and
domains beyond newswire.

\section{Conclusion}
\label{sec:conclusions}

We have analyzed the spans of five Spanish NER datasets along novelty, intrinsic and
contextual dimensions. The two newswire benchmarks largely
reuse training spans, consist mostly of short, title-cased spans, and have almost the same
profile. An F1 score on these benchmarks can only be interpreted together with a description
of the spans the test set contains and of their relation to the training set. We propose
that NER datasets be documented with span profiles of this kind, and that new Spanish
benchmarks be designed to cover the spans and contexts that the current ones leave out.

\section{Limitations}
\label{sec:limitations}

The analysis profiles datasets only. It shows what the test sets contain, not how systems
perform on each kind of span; whether systems fail on new or atypical spans remains
untested. Spans are new with respect to the training split, but pretrained language models
may have encountered them during pretraining. The five datasets differ at once in domain,
size, label set and annotation method, so differences between their profiles cannot be
attributed to any single factor. Shape scores come from character language models trained
on each dataset's own training split: they can be compared within a dataset but not across
datasets, and they come from one training run (one seed), so their stability across seeds
has not been checked. Finally, WikiANN is a silver standard dataset, as labels are produced automatically.

%\section*{Agradecimientos}

%Los siguientes párrafos llevan una sangría en la primera línea de
%0,5 cm. El resto del texto vendrá con fuente Times New Roman

\bibliographystyle{fullname}
\bibliography{EjemploARTsepln}

@inproceedings{alvarez2020two,
  title={Two Models for Named Entity Recognition in {S}panish. Submission to the {CAPITEL} Shared Task at {IberLEF} 2020},
  author={{\'A}lvarez Mellado, Elena},
  booktitle={Proceedings of the Iberian Languages Evaluation Forum (IberLEF 2020)},
  series={CEUR Workshop Proceedings},
  volume={2664},
  pages={64--70},
  address={M{'a}laga, Spain},
  year={2020}
}

@inproceedings{bernier-colborne_hardeval_2020,
    title = "{H}ard{E}val: Focusing on Challenging Tokens to Assess Robustness of {NER}",
    author = "Bernier-Colborne, Gabriel  and
      Langlais, Phillippe",
    editor = "Calzolari, Nicoletta  and
      B{\'e}chet, Fr{\'e}d{\'e}ric  and
      Blache, Philippe  and
      Choukri, Khalid  and
      Cieri, Christopher  and
      Declerck, Thierry  and
      Goggi, Sara  and
      Isahara, Hitoshi  and
      Maegaard, Bente  and
      Mariani, Joseph  and
      Mazo, H{\'e}l{\`e}ne  and
      Moreno, Asuncion  and
      Odijk, Jan  and
      Piperidis, Stelios",
    booktitle = "Proceedings of the Twelfth Language Resources and Evaluation Conference",
    month = may,
    year = "2020",
    address = "Marseille, France",
    publisher = "European Language Resources Association",
    url = "https://aclanthology.org/2020.lrec-1.211/",
    pages = "1704--1711",
    language = "eng",
    ISBN = "979-10-95546-34-4"
}

@inproceedings{papay-etal-2020-dissecting,
    title = "Dissecting Span Identification Tasks with Performance Prediction",
    author = "Papay, Sean  and
      Klinger, Roman  and
      Pad{\'o}, Sebastian",
    editor = "Webber, Bonnie  and
      Cohn, Trevor  and
      He, Yulan  and
      Liu, Yang",
    booktitle = "Proceedings of the 2020 Conference on Empirical Methods in Natural Language Processing ({EMNLP})",
    month = nov,
    year = "2020",
    address = "Online",
    publisher = "Association for Computational Linguistics",
    url = "https://aclanthology.org/2020.emnlp-main.396/",
    doi = "10.18653/v1/2020.emnlp-main.396",
    pages = "4881--4895"
}

@inproceedings{ratinov-roth-2009-design,
    title = "Design Challenges and Misconceptions in Named Entity Recognition",
    author = "Ratinov, Lev  and
      Roth, Dan",
    editor = "Stevenson, Suzanne  and
      Carreras, Xavier",
    booktitle = "Proceedings of the Thirteenth Conference on Computational Natural Language Learning ({C}o{NLL}-2009)",
    month = jun,
    year = "2009",
    address = "Boulder, Colorado",
    publisher = "Association for Computational Linguistics",
    url = "https://aclanthology.org/W09-1119/",
    pages = "147--155"
}

@inproceedings{tjong-kim-sang-2002-introduction,
    title = "Introduction to the {C}o{NLL}-2002 Shared Task: Language-Independent Named Entity Recognition",
    author = "Tjong Kim Sang, Erik F.",
    booktitle = "{COLING}-02: The 6th Conference on Natural Language Learning 2002 ({C}o{NLL}-2002)",
    year = "2002",
    url = "https://aclanthology.org/W02-2024/"
}

@inproceedings{malmasi-etal-2022-multiconer,
    title = "{M}ulti{C}o{NER}: A Large-scale Multilingual Dataset for Complex Named Entity Recognition",
    author = "Malmasi, Shervin  and
      Fang, Anjie  and
      Fetahu, Besnik  and
      Kar, Sudipta  and
      Rokhlenko, Oleg",
    editor = "Calzolari, Nicoletta  and
      Huang, Chu-Ren  and
      Kim, Hansaem  and
      Pustejovsky, James  and
      Wanner, Leo  and
      Choi, Key-Sun  and
      Ryu, Pum-Mo  and
      Chen, Hsin-Hsi  and
      Donatelli, Lucia  and
      Ji, Heng  and
      Kurohashi, Sadao  and
      Paggio, Patrizia  and
      Xue, Nianwen  and
      Kim, Seokhwan  and
      Hahm, Younggyun  and
      He, Zhong  and
      Lee, Tony Kyungil  and
      Santus, Enrico  and
      Bond, Francis  and
      Na, Seung-Hoon",
    booktitle = "Proceedings of the 29th International Conference on Computational Linguistics",
    month = oct,
    year = "2022",
    address = "Gyeongju, Republic of Korea",
    publisher = "International Committee on Computational Linguistics",
    url = "https://aclanthology.org/2022.coling-1.334/",
    pages = "3798--3809"
}

@inproceedings{pan-etal-2017-cross,
    title = "Cross-lingual Name Tagging and Linking for 282 Languages",
    author = "Pan, Xiaoman  and
      Zhang, Boliang  and
      May, Jonathan  and
      Nothman, Joel  and
      Knight, Kevin  and
      Ji, Heng",
    editor = "Barzilay, Regina  and
      Kan, Min-Yen",
    booktitle = "Proceedings of the 55th Annual Meeting of the {A}ssociation for {C}omputational {L}inguistics (Volume 1: Long Papers)",
    month = jul,
    year = "2017",
    address = "Vancouver, Canada",
    publisher = "Association for Computational Linguistics",
    url = "https://aclanthology.org/P17-1178/",
    doi = "10.18653/v1/P17-1178",
    pages = "1946--1958"
}

@inproceedings{gonzalez-agirre-etal-2019-pharmaconer,
    title = "{P}harma{C}o{NER}: Pharmacological Substances, Compounds and proteins Named Entity Recognition track",
    author = "Gonzalez-Agirre, Aitor  and
      Marimon, Montserrat  and
      Intxaurrondo, Ander  and
      Rabal, Obdulia  and
      Villegas, Marta  and
      Krallinger, Martin",
    editor = "Jin-Dong, Kim  and
      Claire, N{\'e}dellec  and
      Robert, Bossy  and
      Louise, Del{\'e}ger",
    booktitle = "Proceedings of the 5th Workshop on {B}io{NLP} Open Shared Tasks",
    month = nov,
    year = "2019",
    address = "Hong Kong, China",
    publisher = "Association for Computational Linguistics",
    url = "https://aclanthology.org/D19-5701/",
    doi = "10.18653/v1/D19-5701",
    pages = "1--10"
}

@inproceedings{ramshaw-marcus-1995-text,
    title = "Text Chunking using Transformation-Based Learning",
    author = "Ramshaw, Lance  and
      Marcus, Mitch",
    booktitle = "Third Workshop on Very Large Corpora",
    year = "1995",
    url = "https://aclanthology.org/W95-0107/"
}

@inproceedings{porta-zamorano-espinosa-anke-2020-capitel,
  title={Overview of {CAPITEL} Shared Tasks at {IberLEF} 2020: Named Entity Recognition and Universal Dependencies Parsing},
  author={Porta-Zamorano, Jordi and Espinosa-Anke, Luis},
  booktitle={Proceedings of the Iberian Languages Evaluation Forum (IberLEF 2020)},
  series={CEUR Workshop Proceedings},
  volume={2664},
  pages={31--38},
  address={M{\'a}laga, Spain},
  year={2020}
}

@inproceedings{fu-etal-2020-interpretable,
    title = "Interpretable Multi-dataset Evaluation for Named Entity Recognition",
    author = "Fu, Jinlan  and
      Liu, Pengfei  and
      Neubig, Graham",
    editor = "Webber, Bonnie  and
      Cohn, Trevor  and
      He, Yulan  and
      Liu, Yang",
    booktitle = "Proceedings of the 2020 Conference on Empirical Methods in Natural Language Processing ({EMNLP})",
    month = nov,
    year = "2020",
    address = "Online",
    publisher = "Association for Computational Linguistics",
    url = "https://aclanthology.org/2020.emnlp-main.489/",
    doi = "10.18653/v1/2020.emnlp-main.489",
    pages = "6058--6069"
}

@inproceedings{lin-etal-2020-rigorous,
    title = "A Rigorous Study on Named Entity Recognition: Can Fine-tuning Pretrained Model Lead to the Promised Land?",
    author = "Lin, Hongyu  and
      Lu, Yaojie  and
      Tang, Jialong  and
      Han, Xianpei  and
      Sun, Le  and
      Wei, Zhicheng  and
      Yuan, Nicholas Jing",
    editor = "Webber, Bonnie  and
      Cohn, Trevor  and
      He, Yulan  and
      Liu, Yang",
    booktitle = "Proceedings of the 2020 Conference on Empirical Methods in Natural Language Processing ({EMNLP})",
    month = nov,
    year = "2020",
    address = "Online",
    publisher = "Association for Computational Linguistics",
    url = "https://aclanthology.org/2020.emnlp-main.592/",
    doi = "10.18653/v1/2020.emnlp-main.592",
    pages = "7291--7300"
}

@article{bender-friedman-2018-data,
    title = "Data Statements for Natural Language Processing: Toward Mitigating System Bias and Enabling Better Science",
    author = "Bender, Emily M.  and
      Friedman, Batya",
    editor = "Lee, Lillian  and
      Johnson, Mark  and
      Toutanova, Kristina  and
      Roark, Brian",
    journal = "Transactions of the Association for Computational Linguistics",
    volume = "6",
    year = "2018",
    address = "Cambridge, MA",
    publisher = "MIT Press",
    url = "https://aclanthology.org/Q18-1041/",
    doi = "10.1162/tacl_a_00041",
    pages = "587--604"
}

@article{augenstein-etal-2017-generalisation,
  title={Generalisation in named entity recognition: A quantitative analysis},
  author={Augenstein, Isabelle and Derczynski, Leon and Bontcheva, Kalina},
  journal={Computer Speech \& Language},
  volume={44},
  pages={61--83},
  year={2017},
  doi={10.1016/j.csl.2017.01.012}
}

@article{alvarez-mellado-gonzalo-2024-characterizing,
  title={Characterizing Spans for Sequence Labeling: A Case on Anglicism Detection},
  author={{\'A}lvarez Mellado, Elena and Gonzalo Arroyo, Julio},
  journal={Procesamiento del Lenguaje Natural},
  number={73},
  pages={235--246},
  year={2024}
}

@inproceedings{tu-lignos-2021-tmr,
    title = "{TMR}: Evaluating {NER} Recall on Tough Mentions",
    author = "Tu, Jingxuan  and
      Lignos, Constantine",
    editor = "Sorodoc, Ionut-Teodor  and
      Sushil, Madhumita  and
      Takmaz, Ece  and
      Agirre, Eneko",
    booktitle = "Proceedings of the 16th Conference of the {E}uropean Chapter of the {A}ssociation for {C}omputational {L}inguistics: Student Research Workshop",
    month = apr,
    year = "2021",
    address = "Online",
    publisher = "Association for Computational Linguistics",
    url = "https://aclanthology.org/2021.eacl-srw.21/",
    doi = "10.18653/v1/2021.eacl-srw.21",
    pages = "155--163"
}

@inproceedings{gorman-bedrick-2019-need,
    title = "We Need to Talk about Standard Splits",
    author = "Gorman, Kyle  and
      Bedrick, Steven",
    editor = "Korhonen, Anna  and
      Traum, David  and
      M{\`a}rquez, Llu{\'i}s",
    booktitle = "Proceedings of the 57th Annual Meeting of the {A}ssociation for {C}omputational {L}inguistics",
    month = jul,
    year = "2019",
    address = "Florence, Italy",
    publisher = "Association for Computational Linguistics",
    url = "https://aclanthology.org/P19-1267/",
    doi = "10.18653/v1/P19-1267",
    pages = "2786--2791"
}

@inproceedings{sogaard-etal-2021-need,
    title = "We Need To Talk About Random Splits",
    author = "S{\o}gaard, Anders  and
      Ebert, Sebastian  and
      Bastings, Jasmijn  and
      Filippova, Katja",
    editor = "Merlo, Paola  and
      Tiedemann, Jorg  and
      Tsarfaty, Reut",
    booktitle = "Proceedings of the 16th Conference of the {E}uropean Chapter of the {A}ssociation for {C}omputational {L}inguistics: Main Volume",
    month = apr,
    year = "2021",
    address = "Online",
    publisher = "Association for Computational Linguistics",
    url = "https://aclanthology.org/2021.eacl-main.156/",
    doi = "10.18653/v1/2021.eacl-main.156",
    pages = "1823--1832"
}

@inproceedings{lin-etal-2021-rockner,
    title = "{R}ock{NER}: A Simple Method to Create Adversarial Examples for Evaluating the Robustness of Named Entity Recognition Models",
    author = "Lin, Bill Yuchen  and
      Gao, Wenyang  and
      Yan, Jun  and
      Moreno, Ryan  and
      Ren, Xiang",
    editor = "Moens, Marie-Francine  and
      Huang, Xuanjing  and
      Specia, Lucia  and
      Yih, Scott Wen-tau",
    booktitle = "Proceedings of the 2021 Conference on Empirical Methods in Natural Language Processing",
    month = nov,
    year = "2021",
    address = "Online and Punta Cana, Dominican Republic",
    publisher = "Association for Computational Linguistics",
    url = "https://aclanthology.org/2021.emnlp-main.302/",
    doi = "10.18653/v1/2021.emnlp-main.302",
    pages = "3728--3737"
}

@inproceedings{vajjala-balasubramaniam-2022-really,
    title = "What do we really know about State of the Art {NER}?",
    author = "Vajjala, Sowmya  and
      Balasubramaniam, Ramya",
    editor = "Calzolari, Nicoletta  and
      B{\'e}chet, Fr{\'e}d{\'e}ric  and
      Blache, Philippe  and
      Choukri, Khalid  and
      Cieri, Christopher  and
      Declerck, Thierry  and
      Goggi, Sara  and
      Isahara, Hitoshi  and
      Maegaard, Bente  and
      Mariani, Joseph  and
      Mazo, H{\'e}l{\`e}ne  and
      Odijk, Jan  and
      Piperidis, Stelios",
    booktitle = "Proceedings of the Thirteenth Language Resources and Evaluation Conference",
    month = jun,
    year = "2022",
    address = "Marseille, France",
    publisher = "European Language Resources Association",
    url = "https://aclanthology.org/2022.lrec-1.643/",
    pages = "5983--5993"
}

\appendix
\section{Additional figures}
\label{app:figures}

This appendix contains the figures referred to in Section~\ref{sec:results} that are not shown in the main text.

\begin{figure*}[t]
  \centering
  \includegraphics[width=0.75\textwidth]{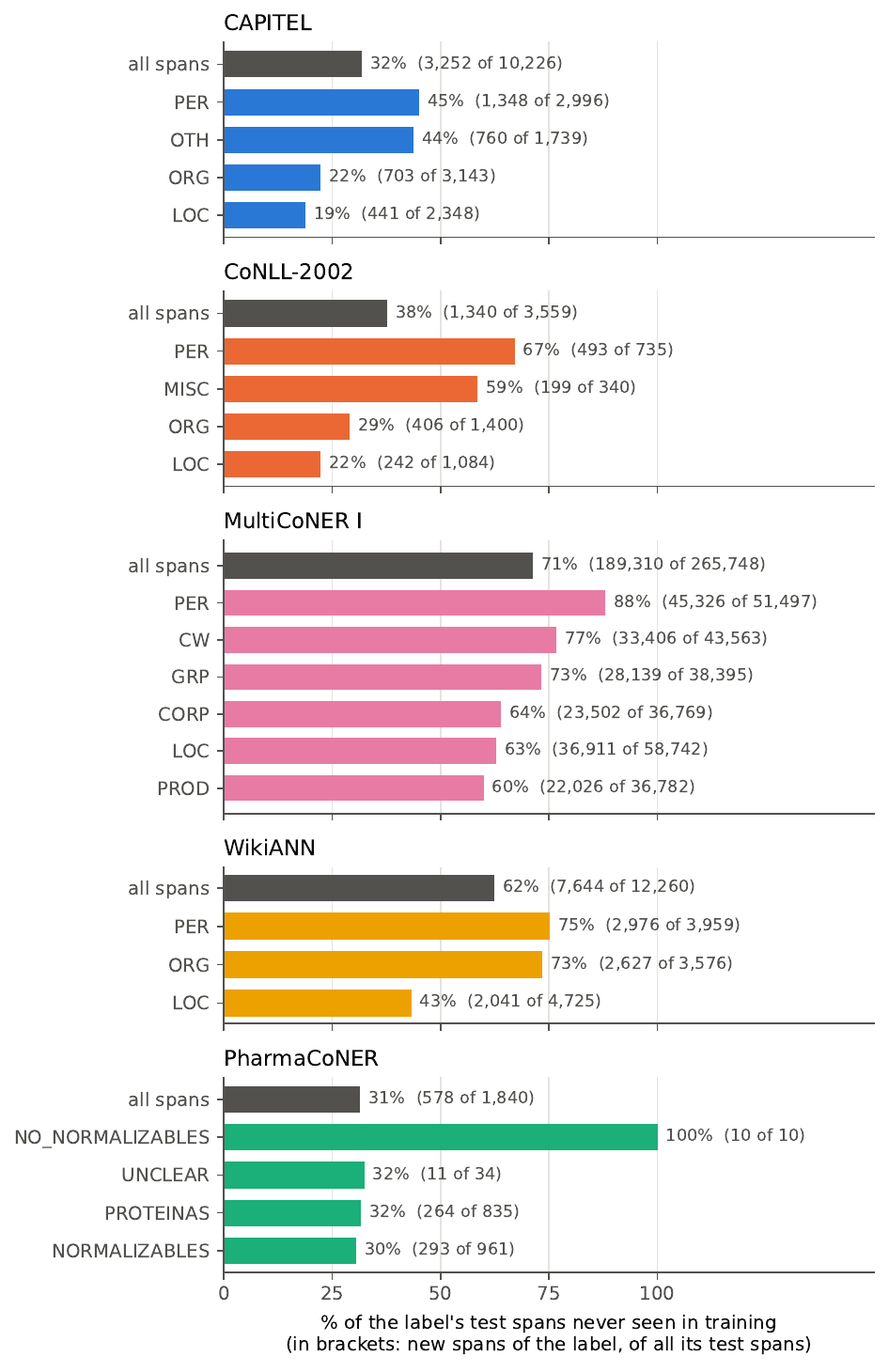}
  \caption{New test spans (never seen in training) per label.}
  \label{fig:newbylabel}
\end{figure*}

\begin{table*}[t]
\begin{center}
\scriptsize
\begin{tabularx}{\textwidth}{@{}lllrX@{}}
\toprule
Dataset & Gold label & Looks like & $n$ & Examples (largest gap first)\\
\midrule
CAPITEL & PER & LOC & 64 & \textit{Piotr Beczala}; \textit{Audaz}; \textit{Brágimo}; \textit{Lisette}; \textit{Viera}\\
 &  & ORG & 38 & \textit{Responsable de Educación para el Desarrollo y Sensibilización}; \textit{Liù}; \textit{Director de Comunicación y Relaciones Institucionales}; \textit{Doctor en Psicología}; \textit{Uribe}\\
 &  & OTH & 114 & \textit{AC3}; \textit{Virtuoso Man}; \textit{TRUMP}; \textit{JLGB}; \textit{Ono}\\
 & LOC & PER & 87 & \textit{Berja}; \textit{Jammu}; \textit{Kenitra}; \textit{Jorine Büthker}; \textit{Morrot}\\
 &  & ORG & 56 & \textit{DC}; \textit{EAU}; \textit{Fundación Mapfre}; \textit{UCI}; \textit{Cygnus}\\
 &  & OTH & 110 & \textit{PCTY}; \textit{Cee}; \textit{Asleep in the Cyclone}; \textit{Despierto en el ciclón}; \textit{Neuruppin}\\
 & ORG & PER & 51 & \textit{Grijalbo}; \textit{Juan Ramón Jiménez}; \textit{Cabreiroá}; \textit{Etxerat}; \textit{Diocesano}\\
 &  & LOC & 59 & \textit{Buño}; \textit{Pyongyang}; \textit{Ipsos}; \textit{Floridita}; \textit{Catedral de Jerez}\\
 &  & OTH & 170 & \textit{psDEg}; \textit{G-5}; \textit{Muchoviaje.com}; \textit{IPCC}; \textit{Eurydice}\\
 & OTH & PER & 81 & \textit{Llorona}; \textit{Jesús Peiro}; \textit{Javier Larrainzar}; \textit{Citröen}; \textit{Ricardo III}\\
 &  & LOC & 32 & \textit{N-634}; \textit{Castelao}; \textit{HAVAIANAS}; \textit{Surkana}; \textit{La Llegada}\\
 &  & ORG & 106 & \textit{EBAU}; \textit{DDCT}; \textit{Repúblicas}; \textit{DCC}; \textit{Caramelo}\\
\midrule
CoNLL-2002 & PER & LOC & 15 & \textit{Chamorro}; \textit{Herminia}; \textit{Vegara}; \textit{Torrens}; \textit{Esparza}\\
 &  & ORG & 10 & \textit{Comisario Europeo de Competencia}; \textit{Consejero de Fomento}; \textit{Universidad Pompeu Fabra}; \textit{Ministro de Gobierno}; \textit{Ministro de Hacienda}\\
 &  & MISC & 24 & \textit{" Forges "}; \textit{Mederos}; \textit{Dueñas}; \textit{Enma Ozores}; \textit{Jeroen Blijlevens}\\
 & LOC & PER & 45 & \textit{Djakovica}; \textit{Bikotx Gane}; \textit{Nis}; \textit{Renedo}; \textit{Albons}\\
 &  & ORG & 26 & \textit{CRO}; \textit{CZE}; \textit{COL}; \textit{Bolsa de Comercio}; \textit{Amazonía}\\
 &  & MISC & 35 & \textit{instalaciones mundial 82}; \textit{Oceanía}; \textit{IRL}; \textit{Kirguizia}; \textit{Virginia}\\
 & ORG & PER & 22 & \textit{Nico Mora}; \textit{Fórum Samitier}; \textit{Goldman Sachs}; \textit{Vallehermoso}; \textit{Bipop-Carire}\\
 &  & LOC & 24 & \textit{Ucín}; \textit{Polti}; \textit{Selle}; \textit{Alitalia}; \textit{Fiorentina}\\
 &  & MISC & 82 & \textit{Rolo 1474}; \textit{' El Mundo '}; \textit{CID/Gallup}; \textit{Fenadismer}; \textit{Unicredit}\\
 & MISC & PER & 9 & \textit{Matilde Valentín}; \textit{Xavier Azkargorta}; \textit{familia Segura}; \textit{Amadeus}; \textit{mar Caspio}\\
 &  & LOC & 10 & \textit{Cruz de Caballero}; \textit{Museo}; \textit{Metalurgia}; \textit{San Francisco de Sales}; \textit{Siurana}\\
 &  & ORG & 28 & \textit{IEH}; \textit{OCM del Vino}; \textit{LCA}; \textit{Tráfico}; \textit{Adriático}\\
\bottomrule
\end{tabularx}

\end{center}
\caption{\label{tab:lookslike}New test spans of one gold label that fit the character model of another label best, for CAPITEL and CoNLL-2002 (same label order as Figure~\ref{fig:lookslike}). $n$: number of distinct new span texts in the pair. $n$ counts new spans only, whereas the percentages in Figure~\ref{fig:lookslike} are computed over all test spans (new and seen), so the two cannot be compared directly. Examples: the five spans with the largest gap between the two models (bits per character).}
\end{table*}

\begin{figure*}[t]
  \centering
  \includegraphics[width=\textwidth]{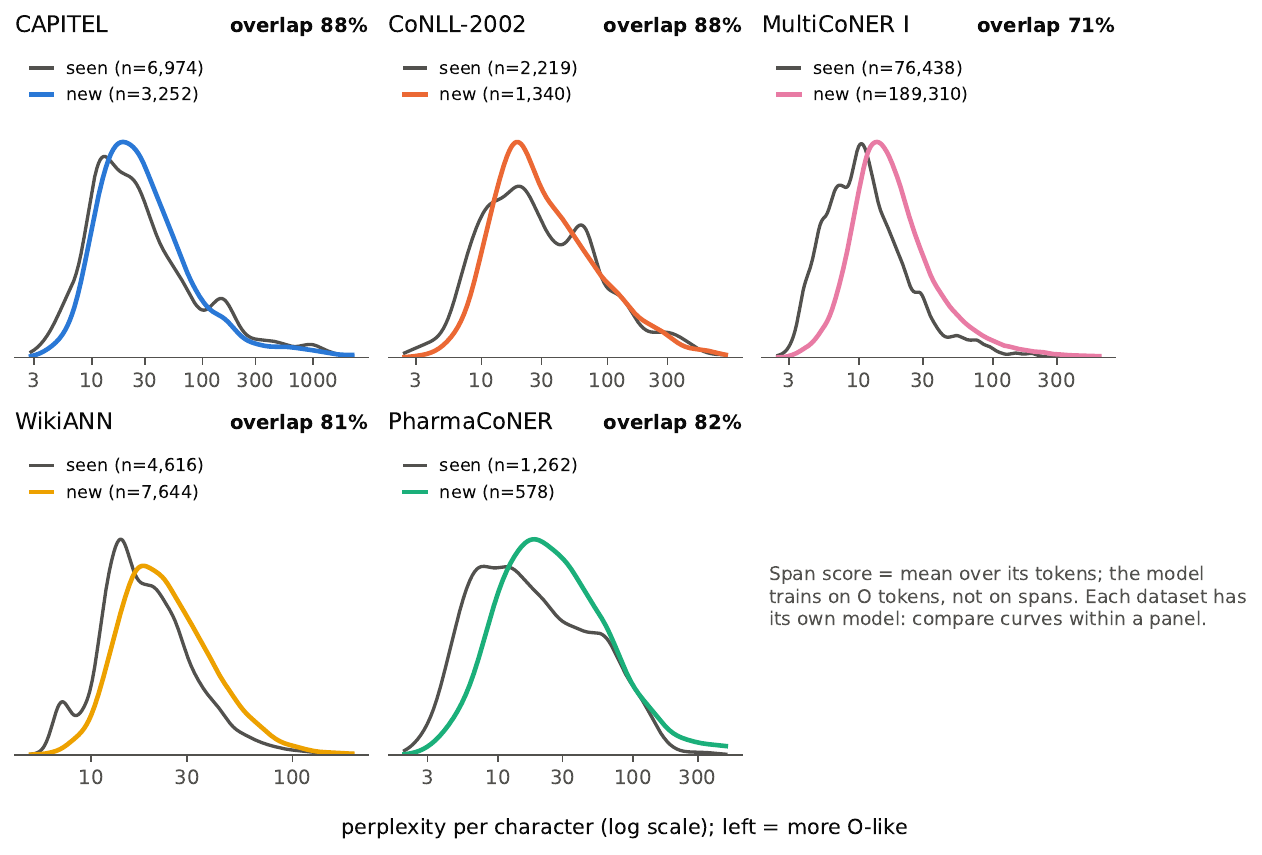}
  \caption{Surprisal of test spans under the O-token model, new vs seen spans.}
  \label{fig:surprisal}
\end{figure*}

\begin{figure*}[t]
  \centering
  \includegraphics[width=\textwidth]{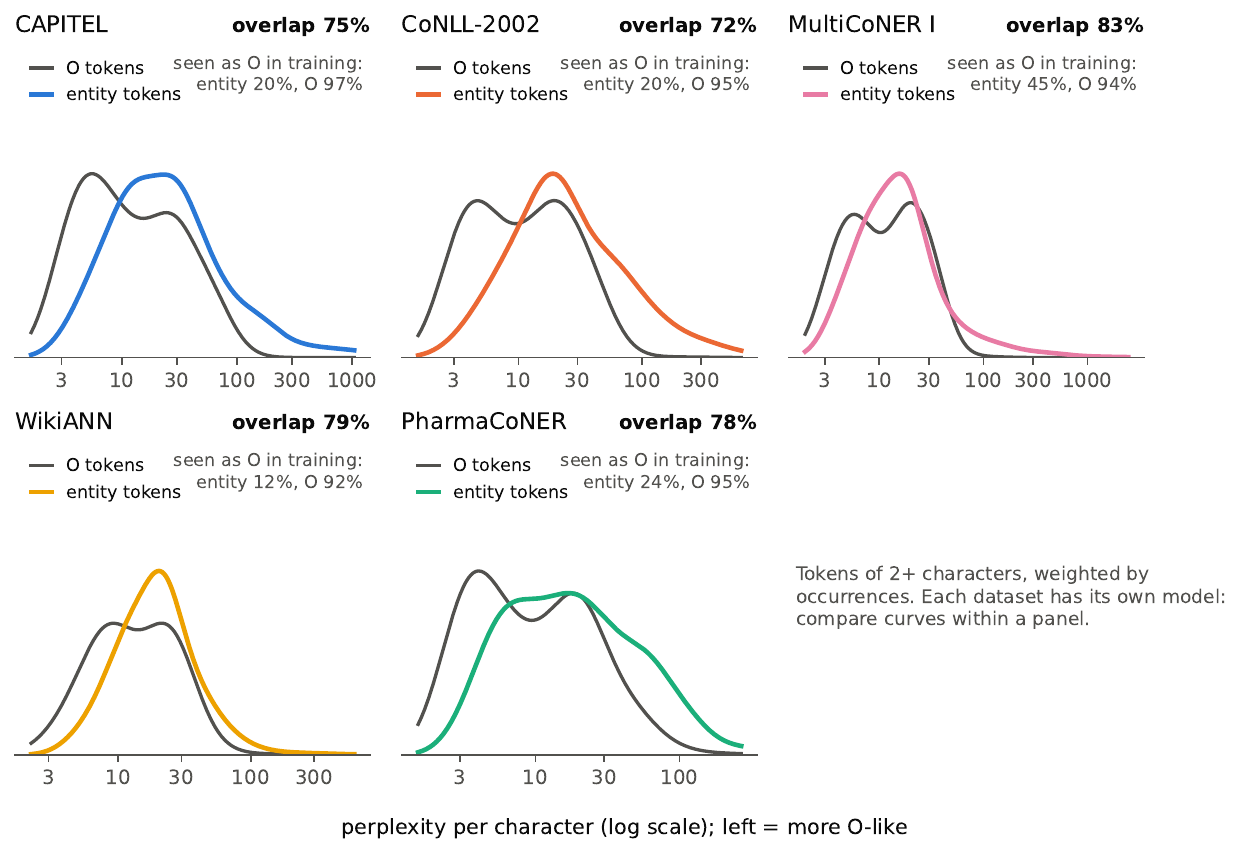}
  \caption{Token surprisal under the O-token model: entity vs O tokens of the test set.}
  \label{fig:tokensurprisal}
\end{figure*}

\begin{figure*}[t]
  \centering
  \includegraphics[width=\textwidth]{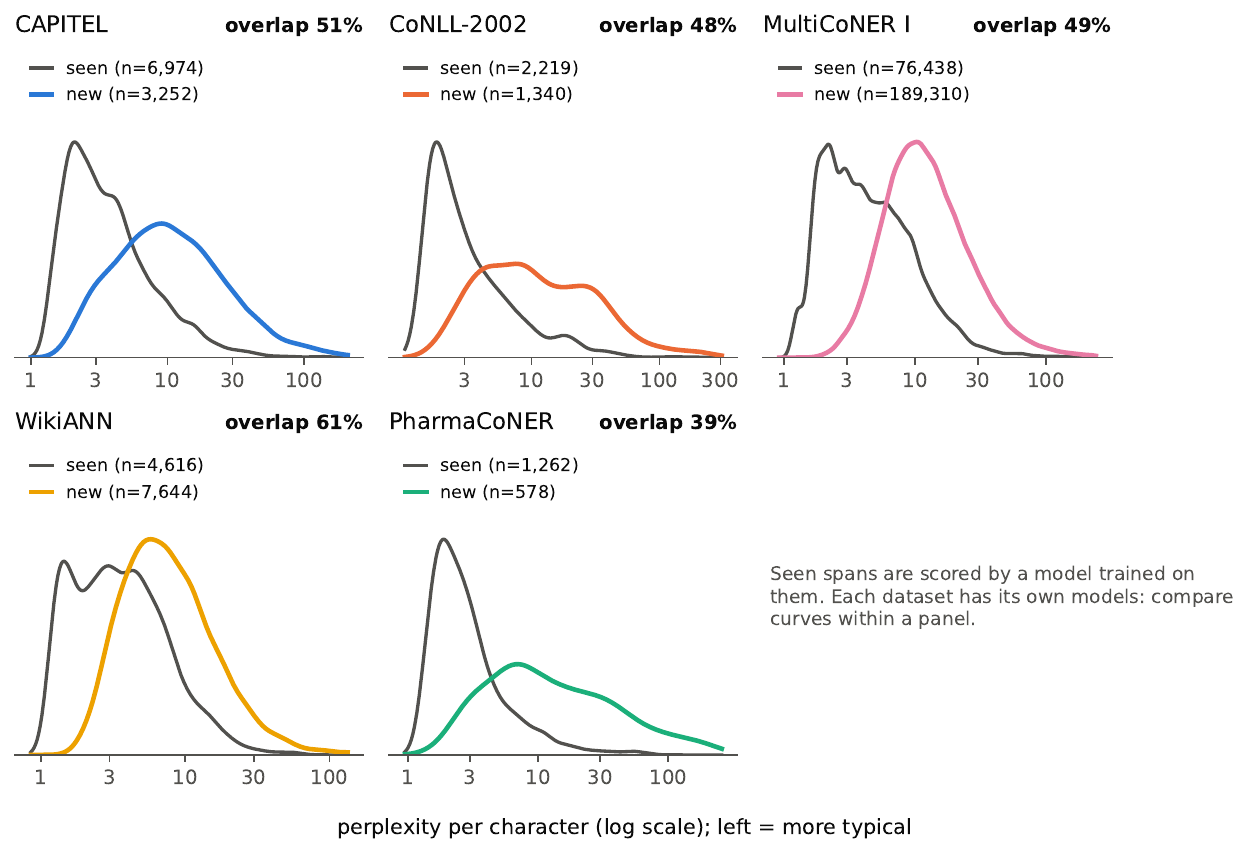}
  \caption{Prototypicality of test spans under the model of their own label, new vs seen spans.}
  \label{fig:prototypicality}
\end{figure*}

\begin{figure*}[t]
  \centering
  \includegraphics[width=0.49\textwidth]{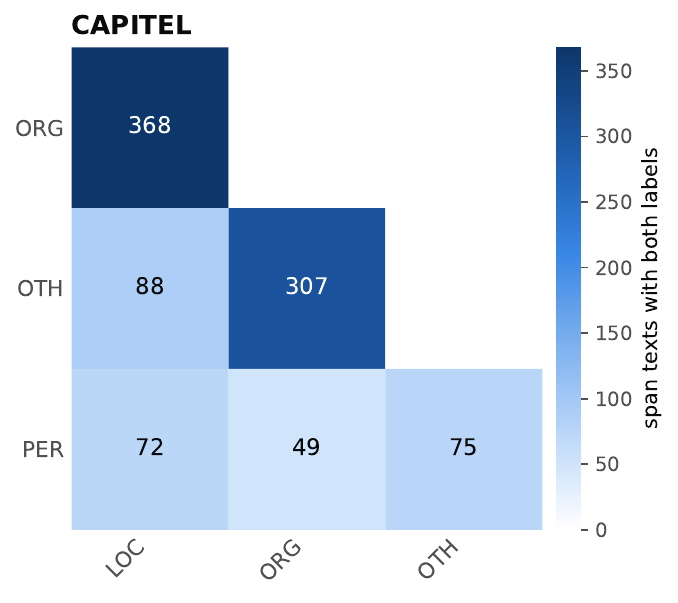}\hfill
  \includegraphics[width=0.49\textwidth]{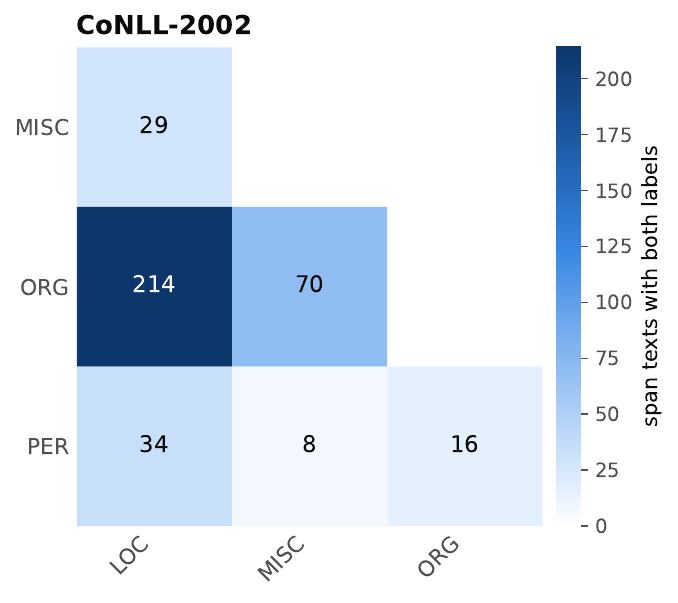}\\[2mm]
  \includegraphics[width=0.49\textwidth]{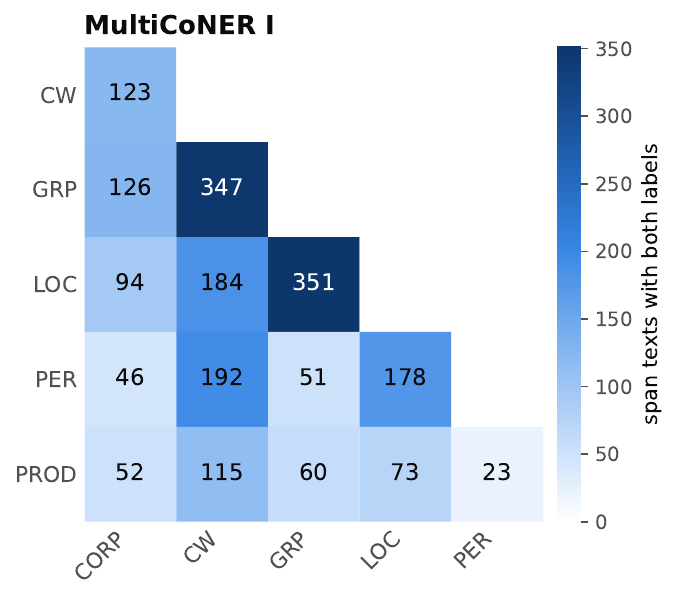}
  \caption{Label pairs carried by the same span text (number of distinct span texts; training and test combined; a text with three labels counts in three cells; pairs with O not shown). WikiANN and PharmaCoNER are not shown.}
  \label{fig:labelpairs}
\end{figure*}
\clearpage

\end{document}